\documentclass[preprint,12pt,a4paper,numbers,sort&compress]{elsarticle}
\usepackage[T1]{fontenc}
\usepackage{amsmath,amssymb}
\usepackage{newtxtext,newtxmath}
\usepackage{booktabs,graphicx,ragged2e,needspace,array,tabularx}
\usepackage[expansion=false]{microtype}
\usepackage{caption,etoolbox}
\usepackage[section]{placeins}
\usepackage[margin=25.4mm,footskip=13mm]{geometry}
\usepackage[hidelinks,hypertexnames=false]{hyperref}
\makeatletter
\def\ps@pprintTitle{%
  \let\@oddhead\@empty
  \let\@evenhead\@empty
  \def\@oddfoot{\hfill\thepage\hfill}%
  \let\@evenfoot\@oddfoot
}
\makeatother
\hypersetup{pdftitle={ASTRA-6D: A dual-scale synthetic and laboratory dataset for monocular and stereo spacecraft pose estimation},pdfauthor={Yifan Yang, Zongwu Xie, Tianqi Tang, Yang Liu, Yonglong Zhang, Shuyuan Li, Guanning Yao}}
\DeclareCaptionFont{paper}{\fontsize{10.1}{11.95}\selectfont}
\renewcommand{\arraystretch}{1.16}
\AtBeginEnvironment{thebibliography}{\fontsize{10.0}{11.65}\selectfont\interlinepenalty=10000\relax}
\begin{document}
\begin{frontmatter}
\title{\textbf{ASTRA-6D: A dual-scale synthetic and laboratory dataset for~monocular and stereo spacecraft pose estimation}}
\author[inst1]{Yifan Yang}
\author[inst1]{Zongwu Xie}
\author[inst1]{Tianqi Tang}
\author[inst1]{Yang Liu\corref{cor1}}
\ead{liuyanghit@hit.edu.cn}
\cortext[cor1]{Corresponding author.}
\author[inst1]{Yonglong Zhang}
\author[inst1]{Shuyuan Li}
\author[inst1]{Guanning Yao}
\affiliation[inst1]{organization={State Key Laboratory of Robotics and Systems, Harbin Institute of Technology},
            city={Harbin},
            postcode={150001},
            state={Heilongjiang},
            country={China}}

\ifdefempty{\elsauthors}{%
  \ifdefempty{\elsaddress}{\patchcmd{\pprintMaketitle}{\vskip36pt}{\vskip2pt}{}{}}{}%
}{}

\begin{abstract}
Public benchmarks for spacecraft pose estimation remain predominantly monocular or purely synthetic, leaving a shortage of open-source resources with calibrated real stereo imagery of physical non-cooperative targets. We present ASTRA-6D v1, an open-source dual-scale dataset releasing 77,476 core images (100,476 with extension), calibrated camera parameters, reference 6D poses, independent stereo-matched depth maps and three-dimensional spacecraft CAD models. At $1{:}5$ scale, ASTRA-6D pairs 5,550 real laboratory stereo pairs with 6,000 synthetic stereo pairs under an identical stereo calibration across physical distances of 0.807--2.273~m (equivalent to 4.04--11.36~m at full scale in terms of apparent angular size), capturing fortyfold illuminance variation (500--20,000~lx) at fixed camera exposure alongside structural and surface differences between the non-cooperative physical mock-up and the nominal CAD model. At full scale, 50,776 monocular renders and 1,800 pose-matched stereo pairs along orbital trajectories compare deep-space black and Earth backgrounds at identical motion states. Benchmark evaluations at 50~mm and 5\textdegree{} show that physics-motivated domain randomization unlocks a consistent 2.76-percentage-point stereo advantage over monocular estimation on real imagery, while twofold target-region enlargement raises distant laboratory pass rates from 22.65\% to 70.97\%. Across full-scale trajectories, estimates remain robust to Earth backgrounds throughout the training range, with failures confined to scale extrapolation at very close range.
\end{abstract}
\end{frontmatter}

\Needspace{8\baselineskip}

\section{Introduction}\label{sec:1}

During a close approach, a camera can resolve the outline of a spacecraft's docking ring well before it can distinguish individual mounting holes along the rim. Under strong reflections, local highlights may obscure those holes even at short range. In non-cooperative rendezvous, the target provides no active pose signal~\cite{opromolla2017review,cassinis2019review,pauly2023survey}. Systems using cooperative markers exploit known surface patterns for localization~\cite{vela2022acta}, whereas vision systems must infer the pose of unmarked, non-cooperative spacecraft solely from their 3D geometry and surface appearance~\cite{capuano2020acta,sharma2020taes,piazza2022jais}.

The SPEED challenge, URSO, SwissCube and SPARK established foundational rendering and recognition benchmarks for orbital vision~\cite{kisantal2020,proenca2020urso,hu2021swisscube,musallam2021spark}. SPEED+ and the SPEC2021 competition introduced robotic testbed imagery for monocular synthetic-to-real evaluation~\cite{park2022,park2021tron,park2023spec}, while SHIRT extended monocular testing to rendezvous trajectories~\cite{park2022shirt,park2023ukf}, and event-camera or lidar datasets added complementary sensing modalities~\cite{rathinam2023spades,benninghoff2014epos,renaut2025eposlid}. In the stereo domain, CROOS-CV pioneered robot-mounted stereo imaging along approach trajectories under varied light angles and shutter settings~\cite{lingenauber2015croos}. Nevertheless, existing public benchmarks still lack a large-scale resource that pairs synthetic training images with real observations under the same calibrated stereo geometry while covering a wide range of illuminance at fixed exposure, structural and surface discrepancies typical of a non-cooperative target, and pose-matched changes in full-scale orbital backgrounds.

\Needspace{7\baselineskip}
A calibrated stereo rig supplies a second line of sight and a metric baseline~\cite{segal2014tcst,pesce2017asr,despond2025}, yet both cameras can simultaneously exhibit large biases when harsh reflections or long stand-off distances degrade upstream landmark localization. Determining when stereo geometry genuinely improves pose accuracy therefore requires paired observations across ranges and illuminance regimes, together with split boundaries that keep acquisition runs intact so adjacent viewpoints from the same trajectory segment do not leak across training and evaluation partitions~\cite{roberts2017cv,kaufman2012leakage,kapoor2023leakage}.

To fill this gap, we publicly release ASTRA-6D v1, an open-source dataset integrating full-scale orbital renderings with synthetic and real laboratory stereo captures of a physical $1{:}5$ non-cooperative spacecraft mock-up (Table~\ref{tab:1}). Within a compact robotic workspace, the scaled testbed reproduces the apparent angular size of a full-scale spacecraft across equivalent ranges of 4.04--11.36~m, linking 6,000 rendered stereo training pairs directly to 5,550 physical stereo pairs under a shared stereo calibration and a fortyfold illuminance span (500--20,000~lx) at fixed exposure and gain. Open-sourcing the raw imagery together with calibrated camera models, reference 6D poses, 3D spacecraft CAD models and independent stereo depth maps enables researchers to project custom landmark sets into both views and benchmark monocular, stereo and depth-assisted pose estimation algorithms on a common footing. Complementing the $1{:}5$ synthetic-to-real benchmark, the full-scale partition provides 50,776 static monocular views (plus a 23,000-frame sequence extension) and 1,800 stereo pairs rendered at matching poses against deep-space black and Earth backgrounds to separate background interference from close-range scale extrapolation.

\begin{table}[!htbp]
\centering
\caption{Selected spacecraft benchmarks and the evaluation question each helps address.}\label{tab:1}
\fontsize{9.6}{11.4}\selectfont
\setlength{\tabcolsep}{4.25pt}
\begin{tabularx}{\linewidth}{@{}l>{\raggedright\arraybackslash}p{.225\linewidth}>{\raggedright\arraybackslash}p{.260\linewidth}>{\raggedright\arraybackslash}X@{}}
\toprule
\textbf{Resource} & \textbf{Observation domain} & \textbf{Composition} & \textbf{Relevant comparison} \\
\midrule
CROOS-CV~\cite{lingenauber2015croos} & Robot-mounted stereo cameras & 180 training and 810 test trajectories & Close approaches at different light angles and shutter settings \\
\addlinespace[2pt]
SPEED+~\cite{park2022} & Synthetic and laboratory monocular images & About 60,000 synthetic and 9,531 real images & Transfer from rendering to laboratory capture \\
\addlinespace[2pt]
SHIRT~\cite{park2022shirt} & Monocular sequences & Two trajectories in simulation and in the laboratory & Tracking along rendezvous trajectories \\
\addlinespace[2pt]
SPADES~\cite{rathinam2023spades} & Event sensing & Synthetic and laboratory event streams & Asynchronous observations of motion \\
\addlinespace[2pt]
EPOS-Lid~\cite{renaut2025eposlid} & Lidar & Synthetic and laboratory point clouds & Pose estimation from 3D returns \\
\midrule
ASTRA-6D & Synthetic mono and stereo, laboratory stereo & 54,376 full-scale images and 11,550 scaled pairs & Stereo transfer by range and light level, paired backgrounds at fixed poses \\
\bottomrule
\end{tabularx}
\end{table}

\Needspace{8\baselineskip}

\section{Dataset structure and partitions}\label{sec:2}

\Needspace{5\baselineskip}
\subsection{Image collections and sampling units}\label{sec:2.1}

\begin{figure}[!htbp]
\centering
\captionsetup{width=0.98\linewidth}
\includegraphics[width=0.85\linewidth]{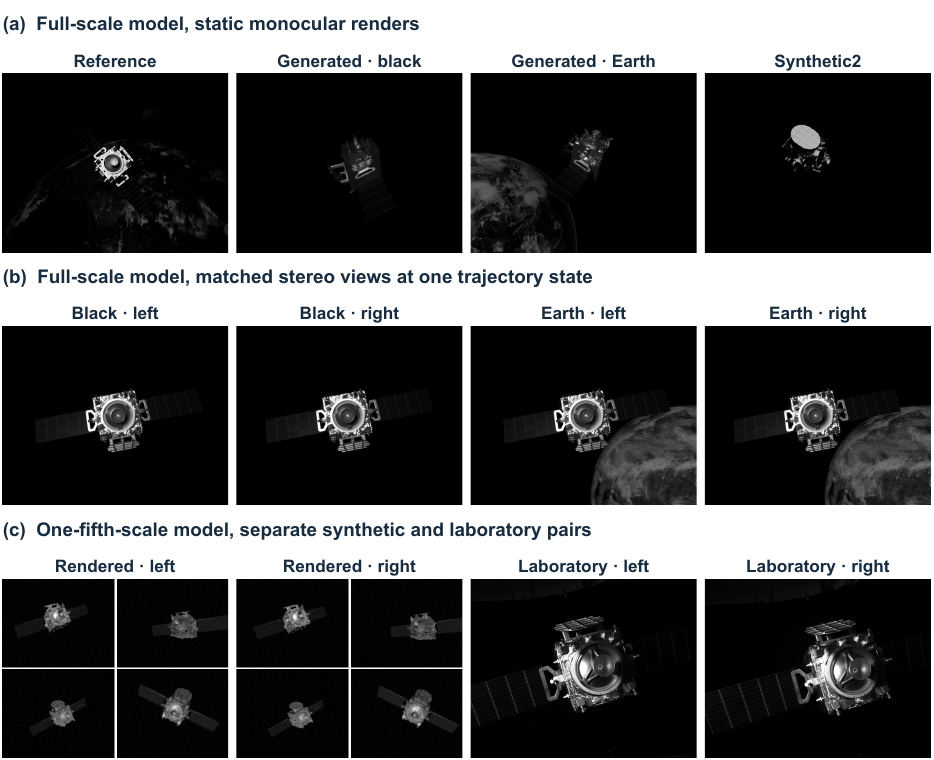}
\caption{Representative images from the core partitions: (a) full-scale static monocular views from the three rendering subsets, including both black and Earth backgrounds; (b) pose-matched full-scale stereo views against black and Earth backgrounds at step 225 of ST03; and (c) four one-fifth-scale synthetic validation pairs followed by a laboratory stereo pair from RT02 (bottom row cropped vertically to a uniform aspect ratio).}\label{fig:1}
\end{figure}

ASTRA-6D v1 contains 50,776 monocular images and 13,350 stereo pairs (Fig.~\ref{fig:1}). Counting each eye once gives 77,476 core images (Table~\ref{tab:2}). A separate extension adds 23,000 monocular frames, bringing the total to 100,476. Pair and trajectory identifiers support single-eye evaluation while preserving the original sampling units.

\begin{table}[!htbp]
\centering
\caption{Core partitions and additional records. Stereo pairs count as two images. The last two rows exclude the extension and incomplete runs from the core total. The extension retains its original splits.}\label{tab:2}
\fontsize{9.6}{11.4}\selectfont
\setlength{\tabcolsep}{5.75pt}
\begin{tabularx}{\linewidth}{@{}lrr>{\raggedright\arraybackslash}X@{}}
\toprule
\textbf{Subset} & \textbf{Samples} & \textbf{Images} & \textbf{Use} \\
\midrule
Synthetic mono, static & 50,776 frames & 50,776 & 40,620 train, 5,656 validation, 4,500 test \\
Synthetic stereo, static & 6,000 pairs & 12,000 & 5,400 train, 600 validation \\
Synthetic stereo, sequences & 1,800 pairs & 3,600 & 3 motions, 2 backgrounds \\
Real stereo, static & 4,600 pairs & 9,200 & Real evaluation, 24 runs \\
Real stereo, sequences & 950 pairs & 1,900 & Real evaluation, 9 trajectories \\
\midrule
Core total &  & 77,476 & All core partitions \\
\midrule
Synthetic mono, sequences & 23,000 frames & 23,000 & Extension, 110 trajectories \\
Real stereo, incomplete & 86 pairs & 172 & Quarantine, 4 runs with data \\
\bottomrule
\end{tabularx}
\end{table}

\FloatBarrier
At $1{:}5$ scale, synthetic and laboratory viewpoints are sampled independently within a common bus-centered coordinate frame, whereas at full scale, 50,776 static monocular images support model training and testing alongside 3,600 paired-background stereo images along approach trajectories. Because the two scales employ distinct camera models, coordinate origins and training splits, pose estimators are trained and evaluated within each scale separately. Across the core and extension partitions, the release catalog indexes 87,126 active records (plus 86 quarantined pairs from interrupted laboratory runs), linking each observation to its images, camera calibration, reference pose and auxiliary geometry products (266.83~GB for the core; 313.38~GB including the extension).

\FloatBarrier

\Needspace{5\baselineskip}
\subsection{Full-scale synthetic observations}\label{sec:2.2}

The full-scale spacecraft model spans $6.845\times2.651\times2.494$~m in a coordinate frame centered on the outer face of the docking ring, with positive $Y$ pointing outward along the ring normal and positive $Z$ directed toward the main antenna. Three static monocular rendering subsets (\texttt{reference}, \texttt{generated} and \texttt{synthetic2}) contribute 15,776, 20,000 and 15,000 grayscale frames at $1296\times1024$ resolution and a focal length of 864~px, retaining each subset's native principal-point convention---$(648,512)$ for \texttt{generated} and $(647.5,511.5)$ for the other two in zero-based pixel coordinates.

Each static monocular record provides a reference pose, axial depth map, valid-depth mask and visible point cloud, with part segmentation and dense 3D coordinate maps included where available. Strict geometry quality flags retain 50,741 frames for depth, 50,508 for point clouds and 50,473 for their intersection, while image-based pose experiments use all 50,776 frames. The optional sequence extension adds 60 \texttt{generated} trajectories (300 frames at 20~Hz) and 50 \texttt{synthetic2} trajectories (100 frames at 10~Hz), assigned to splits strictly as complete tracks.

The paired-background full-scale stereo sequences use the same spacecraft mesh observed by a parallel stereo rig with a 0.15~m baseline along three 30~s, 10~Hz approach trajectories (ST01--ST03). Rendering all 900 motion states against both deep-space black and Earth backgrounds produces 1,800 stereo pairs with identical foreground masks and depth maps across scenes (34 point clouds carry quality warnings in the catalog).

\Needspace{5\baselineskip}
\subsection{One-fifth-scale stereo partitions}\label{sec:2.3}

All released poses map object coordinates into a right-handed camera frame ($X$ rightward, $Y$ downward, $Z$ forward) with translations expressed in meters; Section~\ref{sec:3} specifies the shared spacecraft datum and stereo calibration.

To prevent near-duplicate leakage when splitting the 6,000 synthetic stereo pairs, we formed a pose-proximity graph over all pairs. For an object-to-left-camera pose $(R,\mathbf t)$ with camera center $\mathbf c=-R^\top\mathbf t$, an edge connects any two pairs whose camera centers lie within 50~mm and whose relative orientation differs by at most 5\textdegree{} (or that share an identical image). This criterion linked 48 pose pairs and yielded 5,952 connected components (5,905 singletons, 46 doublets and one triplet).

Whole connected components were assigned to training (5,357 components; 5,400 pairs) and validation (595 components; 600 pairs) while balancing 12 strata across rendering gain, stand-off distance (near $<1.6$~m versus far $\ge 1.6$~m) and viewing side (camera-center $Y<0$ for the docking-ring side and $Y\ge 0$ for the rear, Table~\ref{tab:3}). No duplicate images exist across the inherited full-scale monocular splits or paired stereo sequences.

\begin{table}[!htbp]
\centering
\caption{One-fifth-scale stereo pairs stratified by stand-off range and viewing side. Triplets list counts for low, nominal and high intensity settings; near rear views are present only in simulation.}\label{tab:3}
\fontsize{9.6}{11.4}\selectfont
\begin{tabular*}{\linewidth}{@{\extracolsep{\fill}}lrrrr@{}}
\toprule
\textbf{View} & \textbf{Synthetic train} & \textbf{Synthetic val.} & \textbf{Real static} & \textbf{Real sequences} \\
\midrule
Near ring & 669 / 976 / 692 & 74 / 108 / 77 & 350 / 350 / 400 & 150 / 400 / 0 \\
Near rear & 169 / 218 / 149 & 19 / 24 / 17 & 0 / 0 / 0 & 0 / 0 / 0 \\
Far ring & 610 / 818 / 597 & 68 / 91 / 66 & 900 / 900 / 800 & 0 / 400 / 0 \\
Far rear & 156 / 225 / 121 & 17 / 25 / 14 & 300 / 300 / 300 & 0 / 0 / 0 \\
\midrule
Total & 5,400 & 600 & 4,600 & 950 \\
\bottomrule
\end{tabular*}
\end{table}

\Needspace{8\baselineskip}

\section{The physical target and its synthetic counterpart}\label{sec:3}

\Needspace{5\baselineskip}
\subsection{Physical setup and acquisition sequence}\label{sec:3.1}

\begin{figure}[!htbp]
\centering
\captionsetup{width=0.9\linewidth}
\includegraphics[width=0.86\linewidth]{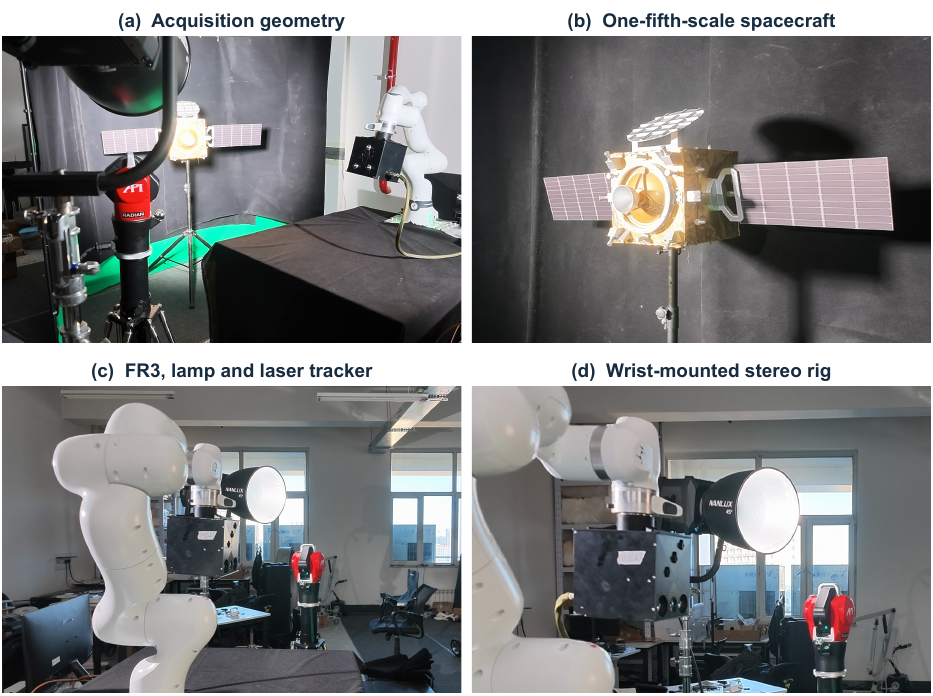}
\caption{Laboratory acquisition testbed: (a) overall camera and target geometry; (b) one-fifth-scale spacecraft model and support; (c) FR3 manipulator, main lamp and API RADIAN laser tracker; and (d) stereo camera rig rigidly mounted on the wrist.}\label{fig:2}
\end{figure}

A seven-axis Franka Research 3 (FR3) manipulator carried two Hikvision monochrome industrial cameras on a rigid wrist mount (Fig.~\ref{fig:2}). The one-fifth-scale satellite model sat on a support against a black backdrop. Its placement stayed fixed during each run as the robot moved the rig between preset viewpoints in sequence. An API RADIAN laser tracker supported initial registration. Recorded robot poses and offline multi-view calibration provided the per-pair references described in Section~\ref{sec:4}.

Each camera recorded $2048\times2048$ grayscale pixels at 8 bits per pixel through a nominal 6~mm lens. The calibrated baseline was 90.30~mm. The intrinsic parameters $(f_x,f_y,c_x,c_y)$ in pixels were $(1942.76,1943.73,1083.50,1020.98)$ for the left camera and $(1935.72,1936.44,1072.81,1044.07)$ for the right. Projection used the original image coordinates with three radial and two tangential distortion coefficients per lens~\cite{brown1971distortion,zhang2000calib}.

The controller checked arrival within 2~mm and 0.3\textdegree{} of each planned viewpoint. After a nominal 0.5~s settling period, software triggered the two cameras in sequence. Of 38 acquisition plans, 33 yielded complete runs, four stopped early and one produced no images. The 86 pairs from interrupted runs remain in quarantine, outside calibration fitting and evaluation.

Twenty-four runs contributed 4,600 static pairs, and nine stop-and-capture trajectories contributed 950 ordered pairs. RT01 samples relative satellite motion in 150 low-illuminance steps. RT02--RT09 each sample an approach in 100 steps at nominal illuminance. The planned interval between states was 0.1~s. Across 941 recorded intervals between consecutive pair triggers, the median was 3.971~s and the range was 3.879--110.955~s.

\Needspace{5\baselineskip}
\subsection{Illuminance at fixed camera settings}\label{sec:3.2}

A 2,400~W NANLUX spotlight, a 150~W Yongnuo lamp and a 10~W panel illuminated the target. Using an illuminance meter at the satellite model, we set the low, nominal and high levels to approximately 500, 2,000 and 20,000~lx, respectively. Both cameras retained an exposure time of $3{,}000\,\mu\mathrm{s}$ (3~ms) and a gain of 5~dB throughout.

\begin{figure}[!htbp]
\centering
\captionsetup{width=0.94\linewidth}
\includegraphics[width=0.94\linewidth]{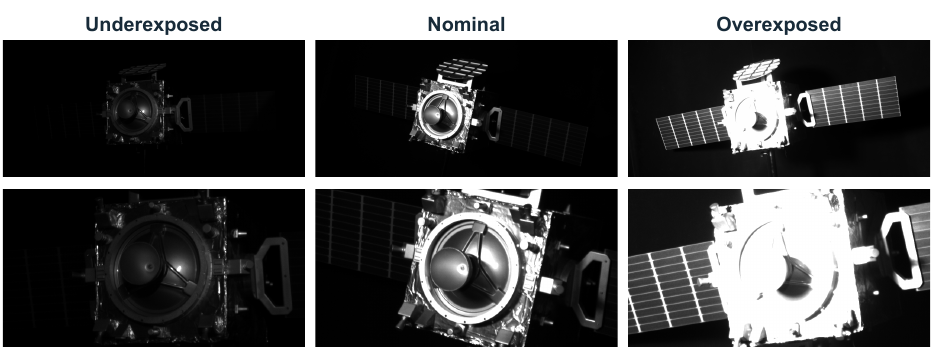}
\caption{Representative left-camera views and docking-ring close-ups from placement PF3 across the three illuminance levels ($\sim$500, 2,000 and 20,000~lx) at fixed 3~ms exposure and 5~dB gain, displayed with original 8-bit grayscale intensities.}\label{fig:3}
\end{figure}

\begin{table}[!htbp]
\centering
\caption{Illuminance at 3~ms and 5~dB. The mean gray level over the full image and the percentage of pixels clipped at 255 are averaged over eyes, then summarized by the median across pairs. Ring usability follows Supplementary Section~S7.}\label{tab:4}
\fontsize{9.6}{11.4}\selectfont
\begin{tabular*}{\linewidth}{@{\extracolsep{\fill}}lrrrrrrr@{}}
\toprule
\textbf{Light} & \textbf{Level (lx)} & \textbf{Runs} & \textbf{Pairs} & \textbf{Gray} & \textbf{Clipped (\%)} & \textbf{Usable} & \textbf{Rate (\%)} \\
\midrule
Low & 500 & 9 & 1,700 & 1.97 & 0.006 & 201 & 11.82 \\
Nominal & 2,000 & 16 & 2,350 & 6.61 & 0.638 & 664 & 28.26 \\
High & 20,000 & 8 & 1,500 & 22.43 & 2.898 & 3 & 0.20 \\
\bottomrule
\end{tabular*}
\end{table}

The docking-ring mounting holes rapidly lose local contrast as highlights saturate (Fig.~\ref{fig:3}). At high illuminance, only 3 of 1,500 pairs met the correspondence criteria in Supplementary Section~S7, compared with 664 of 2,350 at nominal illuminance (Table~\ref{tab:4}).

\Needspace{5\baselineskip}
\subsection{Spacecraft datum and synthetic images}\label{sec:3.3}

The nominal CAD assembly spans $1.369\times0.530\times0.499$ m (91,930 vertices and 189,284 triangles in the simplified calibration mesh; 328,776 triangles in the full-detail release mesh). The spacecraft frame is centered on the $306\times350\times308$ mm bus. The front ring lies at $y=-205$ mm with center $(0,-205,1)$ mm, inner and outer radii of 105 and 119~mm, and 15 holes on a nominal 115~mm radius. The baseline detector learns 12 landmarks, comprising eight rigid bus corners and four cardinal points on the nominal hole circle. These four geometric points are distinct from the 15 physical holes. Supplementary Table~S6 gives the 3D coordinates and channel order of all landmarks at both scales.

\begin{figure}[!htbp]
\centering
\captionsetup{width=0.9\linewidth}
\includegraphics[width=0.9\linewidth]{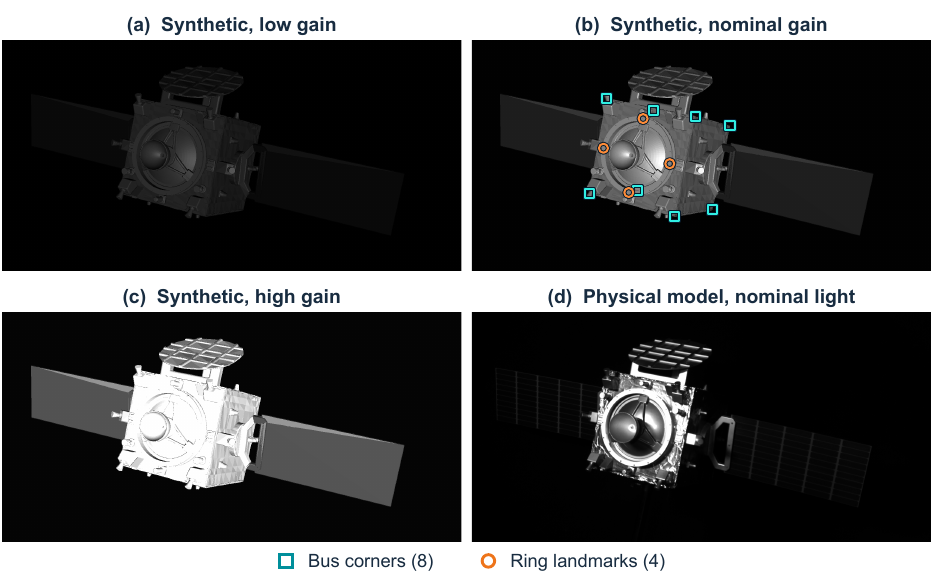}
\caption{Nominal CAD model and physical mock-up at the same left-camera pose in placement PF3: (a--c) illustrative CAD renders at dimensionless gains of 0.36, 1.05 and 2.90, with squares and circles in (b) marking the eight bus-corner and four docking-ring landmarks; and (d) corresponding photograph at nominal illuminance.}\label{fig:4}
\end{figure}

\Needspace{8\baselineskip}
To simulate on-orbit degradation and model mismatch in real non-cooperative targets, the physical model deliberately retains differences in appearance and local structure relative to the nominal CAD assembly (Fig.~\ref{fig:4}). Antenna elements are absent or altered, the reflective gold foil of the multilayer insulation (MLI) has natural wrinkles and is locally lifted or detached, and the solar panels differ slightly in deployment angle and assembly alignment. These features substantially change the radiometric and textural properties of the entire image, while all 12 landmarks used for training remain anchored to the rigid bus and docking ring.

We generated 6,000 synthetic stereo pairs at $256\times256$ pixels per eye using the nominal mesh, scaled intrinsics, lens distortion and calibrated stereo baseline. Camera range was sampled uniformly over 0.75--2.35~m, elevation over $[-25^\circ,25^\circ]$ and roll over $[-35^\circ,35^\circ]$, assigning 80\% of views to the front sector (4,846 pairs) and 20\% to the rear (1,154 pairs). Part-level reflectance, light direction, background noise floor and sensor noise varied randomly across samples under three dimensionless rendering gain tiers (1,782 low, 2,485 nominal and 1,733 high pairs, which group synthetic brightness ordinally rather than calibrating directly to lux). Scaling the calibrated focal lengths and principal points by one-eighth preserves the full camera field of view on the $256\times256$ network grid while keeping distortion coefficients and stereo extrinsics unchanged, whereas the laboratory archive retains full $2048\times2048$ sensor resolution.

\Needspace{12\baselineskip}
\subsection{Equivalent observation range and apparent target scale}\label{sec:3.4}

Within the manipulator workspace, the $1{:}5$ physical mock-up reproduces the apparent angular size of a full-scale spacecraft across close-proximity approach distances. Measuring range $r$ from the left camera center to the bus origin, scaling both target dimensions and camera distance by a factor of five under fixed intrinsics and orientation leaves single-view perspective projection invariant, defining a full-scale equivalent range $r_{\mathrm{eq}}=5r$ of 4.04--11.36~m across the measured 0.807--2.273~m laboratory distances. Because exact two-view disparity equivalence would simultaneously scale the 90.30~mm baseline to 451.5~mm---whereas the separate full-scale stereo sequences use a 150~mm baseline in a ring-centered frame---all laboratory poses and metric errors are reported directly at their physical $1{:}5$ scale.

\begin{figure}[!htbp]
\centering
\captionsetup{width=0.9\linewidth}
\includegraphics[width=0.88\linewidth]{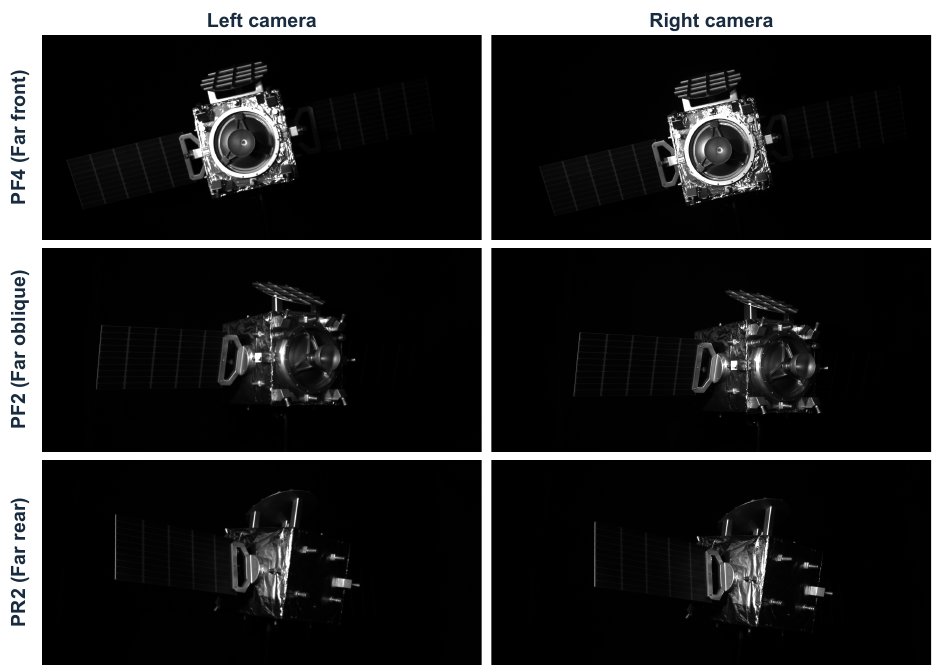}
\caption{Representative laboratory stereo pairs at nominal illuminance from placements PF4 (far front approach), PF2 (far oblique ring side) and PR2 (far oblique rear side), shown with a shared $1600\times740$ window across both eyes.}\label{fig:5}
\end{figure}

\Needspace{8\baselineskip}

\begin{figure}[!htbp]
\centering
\captionsetup{width=0.9\linewidth}
\includegraphics[width=0.79\linewidth]{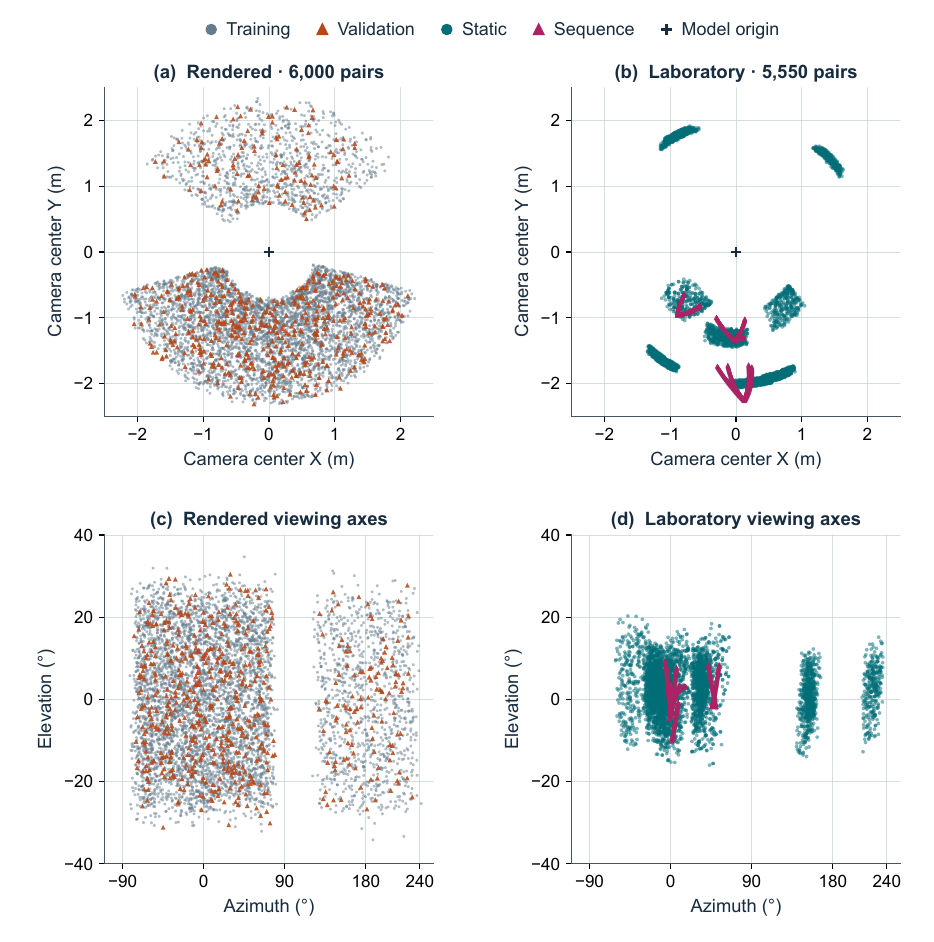}
\caption{Planar projections of the one-fifth-scale camera centers (top) and optical-axis directions (bottom). Azimuth runs from positive Y toward positive X. Elevation is measured above the XY plane. Each point represents one stereo pair.}\label{fig:6}
\end{figure}

The nine placements form two distinct range groups (Figs.~\ref{fig:5} and~\ref{fig:6}). PN1--PN3 provide 1,650 near ring-side pairs, including RT01--RT05. PF1--PF4 provide 3,000 far ring-side pairs, including RT06--RT09 at PF4. PR1 and PR2 add 900 far rear pairs. The 1.6~m split falls between the near and far groups, whose equivalent ranges are 4.04--7.24~m and 8.72--11.36~m, respectively. The synthetic training views span a wider range of optical-axis elevations.

For each left image, we measured the fraction of pixels covered by the nominal spacecraft mesh projected at the reference pose. On the ring side, the median fell from 18.63\% in the near group to 7.47\% in the far group (Supplementary Table~S7). These fractions describe the projected silhouette, including the solar panels, and account for self-occlusion and clipping at the image boundary. Each of the eight approach runs contains 100 pairs. Median camera displacements between successive samples were 4.07--4.54~mm per near run and 6.79--7.56~mm per far run. A single 20~mm neighborhood therefore often contains several consecutive images with varying appearance.

\Needspace{8\baselineskip}

\section{Offline reference poses and consistency checks}\label{sec:4}

\Needspace{5\baselineskip}
\subsection{Transform chain and configuration-dependent compliance compensation}\label{sec:4.1}

Let the rigid transformation matrix $T_{AB}$ map a column vector from frame $B$ to frame $A$. We use $O$ for the robot base, $F$ for the flange, $L$ for the left camera, $R$ for the right camera, and $S$ for the spacecraft datum. Initial hand--eye calibration gives the transform $T_{FL}$ from the left camera to the flange~\cite{tsai1989handeye}. For sample $i$ at placement $p(i)$, the left and right reference poses are

\begin{equation}\label{eq:1}
  T_{LS,i}=\big(T^{\mathrm{meas}}_{OF,i}\,B_i\,T_{FL}\big)^{-1}T_{OS,p(i)},\qquad T_{RS,i}=T_{RL}\,T_{LS,i}.
\end{equation}

\Needspace{5\baselineskip}

The controller records the flange pose $T^{\mathrm{meas}}_{OF,i}$, and each placement has one target transform $T_{OS,p}$. To compensate for repeatable configuration-dependent elastic deflection of the manipulator~\cite{klimchik2018stiffness}, we express the geometric sensitivity terms for 17 local rotation axes in six joint frames and the corresponding terms scaled by gravity moments in the flange frame. The resulting 34-column basis matrix $J_i$ maps the shared coefficient vector $\boldsymbol\theta$ to sample-specific flange corrections in translation $\mathbf d_i$ (mm) and rotation $\boldsymbol\omega_i$ (mrad). For transforms in meters, the compliance correction matrix is

\begin{equation}\label{eq:2}
  \begin{bmatrix}\mathbf d_i\\ \boldsymbol\omega_i\end{bmatrix}=J_i\boldsymbol\theta,\qquad B_i=\begin{bmatrix}\mathrm{Rod}(10^{-3}\boldsymbol\omega_i)&10^{-3}\mathbf d_i\\ \mathbf 0^\top&1\end{bmatrix}.
\end{equation}

Here $\mathrm{Rod}$ maps a rotation vector in radians to $\mathrm{SO}(3)$. In the released pose records, this configuration-dependent correction is absorbed into the effective hand--eye transform $B_iT_{FL}$; Supplementary Section~S1.1 specifies the 34-column compliance basis and the registration offsets for each placement.

\Needspace{5\baselineskip}
\subsection{Image constraints and out-of-fold calibration}\label{sec:4.2}

\Needspace{5\baselineskip}

We refined the stereo transform using surface texture matches and paired ring centers, then fixed $T_{RL}$. Building on the normal residuals at bus edges and docking-ring boundaries used in v2, the v3 fit added matched mounting-hole centers, triangulated depth constraints and 72,218 four-view feature tracks linking stereo views at two poses. We jointly optimized the hand--eye parameters, placement registrations and compliance coefficients $\mathbf x$ by iteratively reweighted least squares~\cite{triggs2000ba}. At each iteration, the increment $\delta$ solves

\begin{equation}\label{eq:3}
  \min_{\delta}\ \sum_g\lambda_g\left\|\mathbf r_g+J_g\delta\right\|_{W_g}^2+\left\|\mathbf x+\delta\right\|_{\Lambda}^2.
\end{equation}

For observation family $g$, $\mathbf r_g$ and $J_g$ are the residual vector and its Jacobian. We define the weighted norm by $\|\mathbf v\|_W^2=\mathbf v^\top W\mathbf v$. The weight matrix $W_g$ balances sample support and adjusts outlier weights. The factor $\lambda_g$ balances the contributions of the observation families, and $\Lambda$ imposes a prior penalty on large corrections (Supplementary Section~S1.2). The fitted hole-circle radius (114.741~mm) and phase shift (2.246\textdegree{}) enter only the hole observation model. The CAD frame and dimensions remain fixed.

The released v1 reference poses were fitted jointly to all 33 complete runs. For an independent geometric check, we also performed three-fold cross-calibration. In each fold we held out entire runs and excluded samples whose joint-angle vectors were less than 0.05~rad from a held-out configuration at the same placement. Both endpoints of every retained four-view track had to lie in the fitting set. We used these out-of-fold reference poses for the following geometric checks and the conditional docking-ring evaluation in Section~\ref{sec:6.6}.

\Needspace{5\baselineskip}
\subsection{Reprojection and relative-motion checks}\label{sec:4.3}

Across the pooled held-out folds, adding hole-center, depth and multi-view track constraints in v3 reduced the median bus-edge reprojection residual from 1.681 to 1.631~px and lowered the ring-center residual from 1.007 to 0.870~px (Table~\ref{tab:5}), with minor trade-offs across individual folds (for example, in fold three the ring-center median improved from 0.929 to 0.821~px while the bus-edge residual shifted from 2.186 to 2.249~px).

\begin{table}[!htbp]
\centering
\caption{Held-out geometric consistency residuals (median / P95). Counts refer to stereo pairs with valid feature observations in the first four rows and within-fold viewpoint links in the last two, where calibrated relative motion is compared against stereo point-cloud registration.}\label{tab:5}
\fontsize{9.6}{11.4}\selectfont
\begin{tabular*}{\linewidth}{@{\extracolsep{\fill}}lcrrr@{}}
\toprule
\textbf{Measure} & \textbf{Unit} & \textbf{Count} & \textbf{v2} & \textbf{v3} \\
\midrule
Bus edge & px & 5,509 & 1.681 / 6.316 & 1.631 / 6.259 \\
Annulus boundary & px & 2,525 & 0.747 / 1.435 & 0.698 / 1.333 \\
Ring center & px & 1,964 & 1.007 / 2.379 & 0.870 / 2.307 \\
Hole depth & mm & 868 & 1.119 / 2.911 & 1.067 / 2.869 \\
\addlinespace[3pt]
Relative translation & mm & 2,953 & 0.893 / 1.990 & 0.796 / 1.776 \\
Relative rotation & \textdegree{} & 2,953 & 0.0837 / 0.2181 & 0.0825 / 0.2205 \\
\bottomrule
\end{tabular*}
\end{table}

\Needspace{7\baselineskip}
Using 39,317 texture matches from 396 held-out pairs, the median point-to-epipolar-line distance was 2.191~px with the original hand--eye transforms, 0.667~px with the initial stereo calibration and 0.298~px with the refined stereo transform. A separate check compares left images from two viewpoints. We require at least 12 matches per link, take the median epipolar distance for each link, then the median over incident links for each image. Across 5,325 contributing images, the median decreased from 0.550~px (v2) to 0.489~px (v3).

\begin{figure}[!htbp]
\centering
\captionsetup{width=0.9\linewidth}
\includegraphics[width=0.9\linewidth]{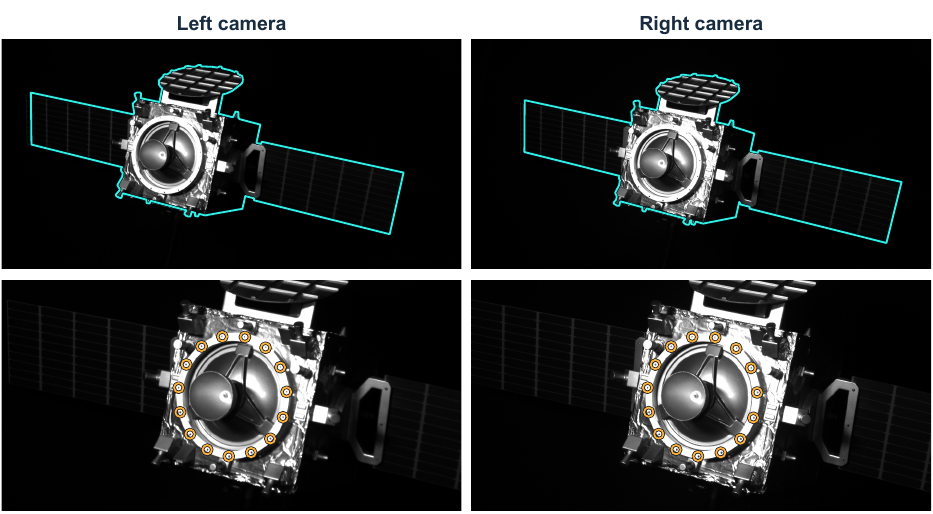}
\caption{Out-of-fold v3 CAD projection check on a withheld stereo pair from placement PF3. Cyan traces the visible model silhouette, and orange circles mark the 15 hole centers at a 115~mm radius using the fitted phase (median hole-center residuals: 1.41~px left, 1.51~px right).}\label{fig:7}
\end{figure}

We also compared the calibrated relative motion between pairs of held-out viewpoints against direct registration of their stereo point clouds: across 2,953 links, the median translation residual decreased from 0.893 to 0.796~mm while median angular consistency remained near 0.083\textdegree{}. Fig.~\ref{fig:7} illustrates the resulting v3 CAD silhouette and reprojection alignment of all 15 mounting holes on a withheld pair from PF3; in a supplementary leave-one-placement-out v2 check, median bus-edge residuals ranged from 0.83 to 3.86~px.

\FloatBarrier

\Needspace{5\baselineskip}
\subsection{Pose-derived geometry and image-matched depth}\label{sec:4.4}

\begin{figure}[!htbp]
\centering
\captionsetup{width=0.94\linewidth}
\includegraphics[width=0.94\linewidth]{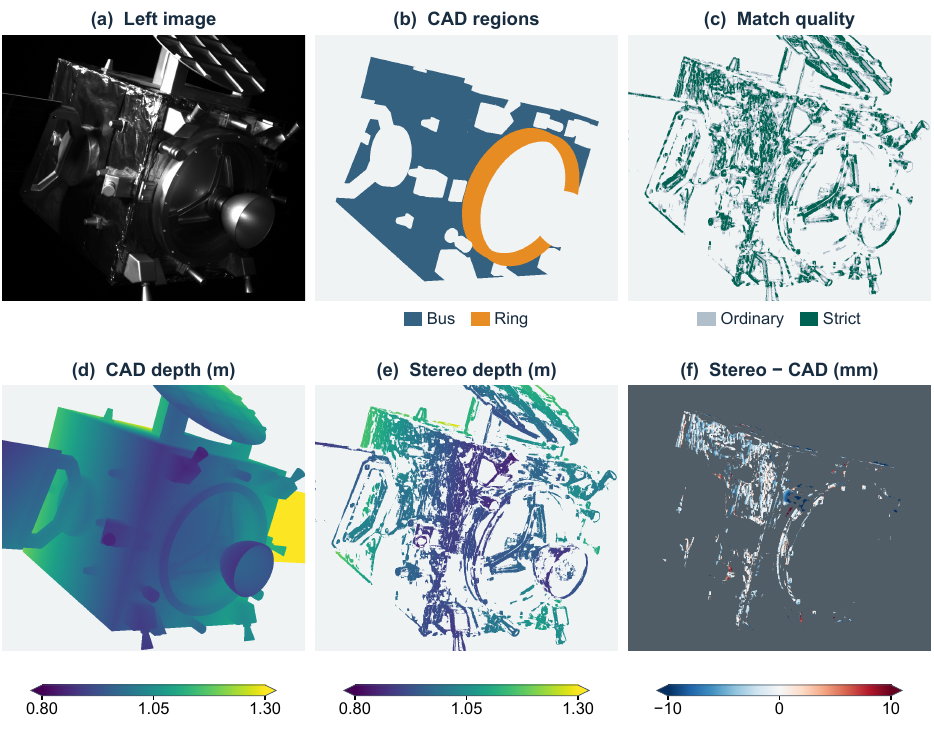}
\caption{Comparison of pose-derived CAD depth and independent image-matched stereo depth on a common crop: (a) left-camera view; (b) nominal bus panels and docking ring; (c) stereo matching confidence categories; (d, e) axial depth maps on the left image grid; and (f) signed stereo-minus-CAD depth differences on strict interior matches (gray indicates unevaluated pixels).}\label{fig:8}
\end{figure}

The nominal mesh and the v3 reference pose yield a visible silhouette, a part ID map, optical-axis depth and a 3D point cloud for each laboratory image. Projection accounts for self-occlusion and image clipping. We keep these reference products separate from the depth maps derived from image-only stereo matching and compare them after inference (Fig.~\ref{fig:8}).

We estimate stereo depth from images alone by semiglobal block matching (SGBM)~\cite{hirschmuller2008} followed by subpixel cross-correlation refinement. Strict matches require a zero-mean normalized cross-correlation coefficient of at least 0.90 and must pass left--right consistency and local texture checks. We store missing depths as zero. Supplementary Section~S1.3 specifies the disparity convention and matching parameters.

\FloatBarrier
We compare axial depths on part interiors visible in both eyes. In each frame, each part region must contain at least 100 strict matches across four or more tiles. We summarize signed and absolute stereo-minus-CAD differences by taking the median within each frame and then across qualifying frames.

Strict matches cover 12.35\% of eligible ring pixels and 14.42\% of eligible bus pixels (Table~\ref{tab:6}). On the 3,521 frames with adequate data for both regions, the median absolute differences are 2.71 and 3.46~mm, respectively. The ring has the smaller value on 73.8\% of those frames.

\begin{table}[!htbp]
\centering
\caption{Stereo versus CAD depth by region. Counts give frames meeting the strict matching criteria over geometrically visible frames. Differences are median absolute / median signed differences (mm). Each region uses its own qualifying frames.}\label{tab:6}
\fontsize{9.6}{11.4}\selectfont
\begin{tabular*}{\linewidth}{@{\extracolsep{\fill}}lrrrr@{}}
\toprule
\textbf{Group} & \textbf{Ring frames} & \textbf{Ring (mm)} & \textbf{Bus frames} & \textbf{Bus (mm)} \\
\midrule
All & 3,521 / 4,650 & 2.71 / -1.09 & 5,477 / 5,550 & 4.26 / -3.07 \\
\addlinespace[3pt]
Static & 2,822 / 3,700 & 3.05 / -1.17 & 4,527 / 4,600 & 4.52 / -3.31 \\
Sequence & 699 / 950 & 1.27 / -0.87 & 950 / 950 & 2.31 / -1.83 \\
\addlinespace[3pt]
Near ring & 1,601 / 1,650 & 1.34 / -0.80 & 1,650 / 1,650 & 2.11 / -1.75 \\
Far ring & 1,920 / 3,000 & 3.74 / -1.67 & 2,927 / 3,000 & 5.23 / -3.99 \\
Far rear & 0 / 0 & n.a. & 900 / 900 & 4.36 / -3.27 \\
\bottomrule
\end{tabular*}
\end{table}

\Needspace{8\baselineskip}

\section{Evaluation design}\label{sec:5}

\Needspace{5\baselineskip}
\subsection{Synthetic training and full-frame evaluation}\label{sec:5.1}

We train all $1{:}5$-scale pose estimators exclusively on 5,400 synthetic stereo training pairs and directly evaluate the final weights from each fixed training schedule on 600 synthetic validation pairs and 5,550 laboratory pairs. We retain all three independent training seeds (4242, 5242 and 6242). No laboratory data are used for gradient updates, normalization statistics or saving checkpoints.

The baseline uses only the current grayscale image or pair. Area averaging reduces the 11,100 laboratory images from $2048\times2048$ to $256\times256$, matching the synthetic grid. Supplementary Section~S5 describes the two-stage comparison of apparent target scales.

The left-eye and stereo fits use predictions from the same detector. CAD depth depends on the reference pose and is unavailable at inference time. Image-matched depth is available independently, but strict matches cover only 12.35\% of eligible ring pixels and 14.42\% of bus pixels (Table~\ref{tab:6}). We use it exclusively for geometric cross-checks and leave sparse depth fusion for future work.

\Needspace{5\baselineskip}
\subsection{Direct regression, keypoint fitting and the augmented baseline}\label{sec:5.2}

The direct regression baseline concatenates the left and right feature vectors from a shared EfficientNet-B3 encoder~\cite{tan2019efficientnet} with their difference. A fully connected head directly predicts 3D translation and a continuous six-component rotation representation~\cite{zhou2019rot6d}.

The keypoint pipeline follows the practice in spacecraft vision of separating image localization from geometric pose estimation~\cite{chen2019iccvw,cassinis2021acta,park2023spnv2}. An EfficientNet-B3 feature pyramid~\cite{lin2017fpn} predicts 12 softmax heatmaps of size $64\times64$ for each eye. Spatial expectation yields continuous subpixel coordinates~\cite{nibali2018dsnt}. The two views serve as independent training samples, and all in-frame projections receive supervision, including self-occluded landmarks. For a given augmentation schedule and seed, the monocular and joint stereo solvers use exactly the same predicted coordinates and confidence scores.

To address intense highlights and shadows on wrinkled reflective MLI under extreme illumination, our strong baseline (+DR) uses physics-motivated image domain randomization. It jointly varies multiscale surface shading, local specular glare, saturation clipping over a wide dynamic range, optical blur, shot and read noise, and local occlusion in synthetic training images. The mild and +DR models share the same training pairs, architecture, 22-epoch schedule, seeds and pose solver. Supplementary Section~S2 lists all hyperparameters.

For perspective-n-point (PnP) fitting, we map the predicted landmarks back to the original pixel coordinates, correct for lens distortion and initialize the monocular pose for each eye by direct linear transformation (DLT)~\cite{hartley2004}. Joint refinement minimizes confidence-weighted reprojection residuals in both eyes~\cite{virtanen2020}, starting from each monocular pose and retaining the lower-cost solution. Because the open-source release includes calibrated camera models, 3D meshes and reference poses, users can also generate annotations for custom landmark sets and evaluate alternative geometric solvers such as EPnP and SQPnP~\cite{lepetit2009epnp,terzakis2020sqpnp} directly across observation groups.

\Needspace{13\baselineskip}
\subsection{Full-scale paired-background sequences}\label{sec:5.3}

For the full-scale experiments, we independently trained a set of keypoint detectors on the 40,620 static monocular training images using the mild schedule and the same three random seeds, resizing each frame proportionally to $256\times202$ with 27-row top and bottom black padding to predict 12 virtual landmarks in the ring-centered frame (Supplementary Section~S6 and Table~S6). Padding and scaling are inverted prior to monocular PnP initialization under the native camera intrinsics, and the same detector processes the left and right views of ST01--ST03 independently before joint stereo refinement with the 0.15~m baseline. Across all 1,800 background-paired eye views, the mean absolute change in background intensity after replacing deep-space black with Earth has a median of 12.75 gray levels (out of 255). The median change in the foreground interior is only 0.75 gray levels after excluding a two-pixel silhouette rim.

\Needspace{5\baselineskip}
\subsection{Metrics and units of analysis}\label{sec:5.4}

Predicted and reference poses $(\widehat R,\widehat{\mathbf t})$ and $(R,\mathbf t)$ are compared in the left-camera (or monocular) frame using absolute translation error $E_t$, angular rotation error $E_R$ and, at full scale, range-normalized relative translation error $E_{\mathrm{rel}}$~\cite{kisantal2020,park2023spec}, clipping the trace argument to $[-1,1]$:

\begin{equation}\label{eq:4}
  \begin{aligned} E_t&=\lVert\widehat{\mathbf t}-\mathbf t\rVert_2,\qquad E_{\mathrm{rel}}=E_t/\lVert\mathbf t\rVert_2,\\ E_R&=\frac{180}{\pi}\arccos\!\left(\frac{\mathrm{tr}(\widehat R^\top R)-1}{2}\right). \end{aligned}
\end{equation}

A $1{:}5$-scale stereo pair passes when $E_t\leq50$~mm and $E_R\leq5^\circ$ simultaneously, whereas full-scale estimates pass at $E_{\mathrm{rel}}\leq0.05$ and $E_R\leq5^\circ$. Each stereo pair contributes once per seed~\cite{hodan2018}; we compute medians and pass rates per seed and report their minimum--maximum range across the three fits, expressing paired pass-rate contrasts in percentage points (pp) averaged over seeds. Upstream landmark localization error is summarized per pair by the median Euclidean offset over all in-frame projections across both eyes on the common 256-pixel full-frame grid.

\Needspace{8\baselineskip}

\section{Results}\label{sec:6}

\Needspace{5\baselineskip}
\subsection{Transfer from rendered to laboratory stereo pairs}\label{sec:6.1}

Trained with mild photometric augmentation, stereo PnP passed all 600 synthetic validation pairs (100\%) for every seed yet transferred to only 11.62--17.14\% of the 5,550 laboratory pairs, while direct stereo regression passed at most five laboratory pairs (Table~\ref{tab:7}). Introducing physics-motivated domain randomization (+DR) on the identical synthetic split raised full-frame laboratory pass rates to 17.23--44.67\% (an average gain of 19.83~pp), even though the three seeds differed by only two passes on synthetic validation versus 956 to 2,479 passes on real imagery.

\begin{table}[!htbp]
\centering
\caption{One-fifth-scale synthetic-to-real transfer by seed on 600 synthetic validation pairs and 5,550 laboratory pairs, reporting median translation error (mm), median rotation error (\textdegree{}) and joint pass rate (\%) at 50~mm and 5\textdegree{}. Monocular (left) and stereo PnP share landmark detections within each seed and schedule.}\label{tab:7}
\fontsize{9.6}{11.4}\selectfont
\renewcommand{\arraystretch}{1.28}
\setlength{\tabcolsep}{2.3pt}
\begin{tabular*}{\linewidth}{@{\extracolsep{\fill}}lrrrrrrr@{}}
\toprule
\textbf{Method} & \textbf{Seed} & \textbf{Syn. mm} & \textbf{Syn. \textdegree{}} & \textbf{Pass \%} & \textbf{Real mm} & \textbf{Real \textdegree{}} & \textbf{Pass \%} \\
\midrule
Direct, stereo & 4242 & 22.18 & 2.55 & 86.50 & 392.07 & 13.01 & 0.04 \\
Direct, stereo & 5242 & 18.51 & 2.50 & 87.50 & 671.63 & 14.53 & 0.00 \\
Direct, stereo & 6242 & 17.41 & 2.17 & 91.83 & 267.16 & 12.31 & 0.09 \\
\midrule
PnP, left & 4242 & 4.96 & 0.78 & 100.00 & 222.94 & 20.03 & 12.41 \\
PnP, left & 5242 & 5.40 & 0.83 & 100.00 & 194.50 & 19.79 & 16.02 \\
PnP, left & 6242 & 4.98 & 0.79 & 100.00 & 336.35 & 22.61 & 10.88 \\
\midrule
PnP, stereo & 4242 & 4.62 & 0.66 & 100.00 & 210.75 & 18.52 & 11.98 \\
PnP, stereo & 5242 & 4.46 & 0.71 & 100.00 & 189.14 & 20.07 & 17.14 \\
PnP, stereo & 6242 & 4.20 & 0.66 & 100.00 & 297.68 & 20.93 & 11.62 \\
\midrule
PnP, left +DR & 4242 & 6.44 & 0.98 & 100.00 & 112.62 & 11.03 & 15.17 \\
PnP, left +DR & 5242 & 6.17 & 1.01 & 99.67 & 40.52 & 4.58 & 40.94 \\
PnP, left +DR & 6242 & 6.15 & 0.94 & 99.67 & 43.31 & 5.41 & 35.84 \\
\midrule
PnP, stereo +DR & 4242 & 5.17 & 0.86 & 100.00 & 100.40 & 10.83 & 17.23 \\
PnP, stereo +DR & 5242 & 5.34 & 0.84 & 99.67 & 36.77 & 4.66 & 44.67 \\
PnP, stereo +DR & 6242 & 5.00 & 0.85 & 99.67 & 40.33 & 5.42 & 38.34 \\
\bottomrule
\end{tabular*}
\end{table}

\begin{figure}[!htbp]
\centering
\includegraphics[width=0.98\linewidth]{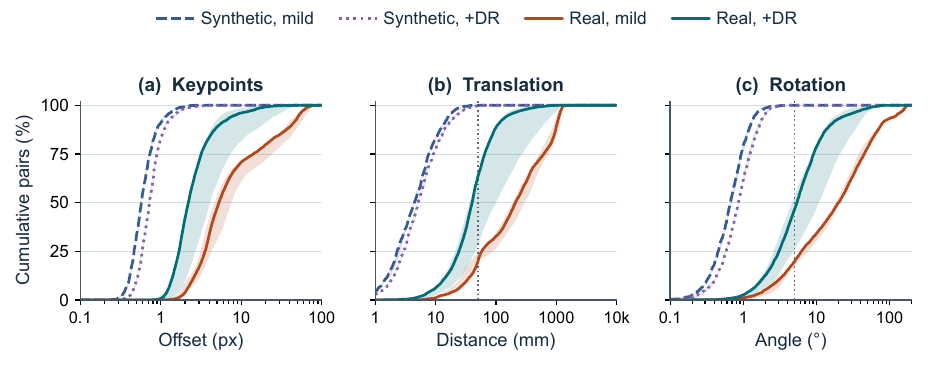}
\caption{Cumulative error distributions for stereo PnP across 600 synthetic validation pairs and 5,550 laboratory pairs under mild augmentation and +DR: (a) within-pair median landmark offset on the 256-px grid; and (b, c) translation and rotation errors. Curves and shaded bands denote the pointwise median and seed range; vertical dotted lines mark 50~mm and 5\textdegree{}.}\label{fig:9}
\end{figure}

Front-end image localization determined the cross-domain degradation even before geometric pose fitting (Fig.~\ref{fig:9}). With mild augmentation, the median landmark offset rose from 0.57--0.58~px on synthetic images to 4.69--7.59~px in the laboratory. With +DR, the real offset fell to 2.18--4.12~px, while the synthetic offset increased to 0.71--0.74~px. The corresponding median absolute depth-axis error on real pairs fell from 162.4--262.4~mm to 28.9--83.6~mm.

\FloatBarrier
\Needspace{5\baselineskip}
\subsection{When does the second view help?}\label{sec:6.2}

The synthetic-to-real gap was not an artifact of viewpoint sampling: reweighting the 12 synthetic validation strata to match laboratory frequencies left the mild stereo PnP median translation error at 5.17--5.77~mm, and excluding the 50 real pairs closest to synthetic training poses left the laboratory pass rate virtually unchanged at 11.51--17.07\% (Supplementary Table~S1). More importantly, comparing monocular and joint stereo PnP reveals the prerequisite for stereo geometry to improve pose estimation. Under mild augmentation, where large landmark errors affected both eyes, switching from left-eye to joint stereo PnP changed the pass rate by +0.47~pp on average, with the sign of the change varying across seeds. Once +DR reduced the median real-image landmark offset to 2.18--4.12~px, however, joint stereo fitting improved laboratory pass rates on every seed (+2.05 to +3.73~pp), achieving a statistically significant mean gain of +2.76~pp (95\% run-level cluster-bootstrap CI: 0.94 to 4.60~pp; Supplementary Table~S2).

\Needspace{5\baselineskip}
\subsection{Effects of apparent target scale and illumination on pose estimation}\label{sec:6.3}

\begin{figure}[!t]
\centering
\captionsetup{width=0.9\linewidth}
\includegraphics[width=0.76\linewidth]{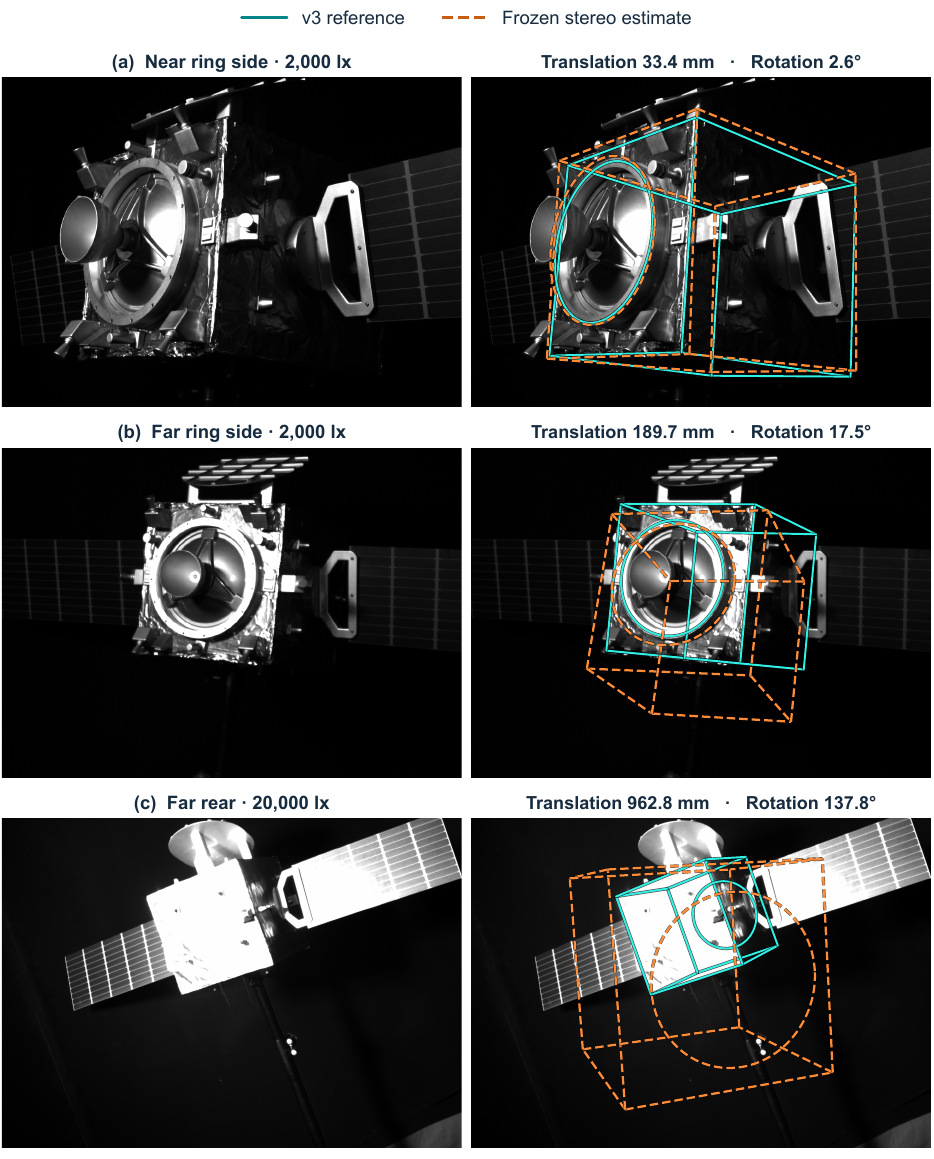}
\caption{Representative left-camera projections of the bus bounding box and nominal docking-ring circle for the mild baseline (seed 4242), illustrating a typical near ring-side pass at 2,000~lx (a), a far ring-side orientation miss at 2,000~lx (b) and a high-illuminance rear-side orientation flip exceeding 90\textdegree{} at 20,000~lx (c).}\label{fig:10}
\end{figure}

Stratifying the static runs decouples stand-off distance, viewing side and illumination (Table~\ref{tab:8}). At nominal illuminance, mild stereo PnP passed 184--256 of 350 near ring-side pairs compared with at most 12 of 900 far ring-side pairs, and failed completely under 20,000~lx far illumination. By contrast, +DR recovered 44--417 of 800 high-illuminance far ring-side pairs and eliminated the high-light landmark breakdown seen in 315 viewpoint-matched high-versus-nominal pairs, narrowing the median landmark-offset penalty from 14.90--29.63~px under mild augmentation to between $-0.06$ and $+0.20$~px (Supplementary Section~S3) and reducing $>90^\circ$ orientation flips on bright rear views (Fig.~\ref{fig:10}) from 204--296 of 300 pairs to at most one per seed. Low-illuminance rear views nevertheless remained challenging (12--13 passes out of 300).

\begin{table}[!htbp]
\centering
\caption{Static laboratory stereo performance stratified by stand-off range, viewing side and illuminance, showing pass counts and median translation error ranges across the three seeds.}\label{tab:8}
\fontsize{9.6}{11.4}\selectfont
\setlength{\tabcolsep}{2.3pt}
\begin{tabular*}{\linewidth}{@{\extracolsep{\fill}}llrrrrr@{}}
\toprule
\textbf{View} & \textbf{Light} & \textbf{Pairs} & \textbf{Mild passes} & \textbf{Mild (mm)} & \textbf{+DR passes} & \textbf{+DR (mm)} \\
\midrule
Near ring & Low & 350 & 171--186 & 25.0--33.4 & 214--225 & 20.9--27.4 \\
Near ring & Nominal & 350 & 184--256 & 26.0--39.5 & 191--289 & 19.4--47.0 \\
Near ring & High & 400 & 20--78 & 56.5--131.2 & 234--259 & 20.7--31.9 \\
\addlinespace[3pt]
Far ring & Low & 900 & 1--2 & 255.4--420.7 & 81--158 & 54.4--161.4 \\
Far ring & Nominal & 900 & 0--12 & 168.0--280.9 & 9--307 & 40.5--188.5 \\
Far ring & High & 800 & 0 & 811.4--1110.8 & 44--417 & 26.9--95.6 \\
\addlinespace[3pt]
Far rear & Low & 300 & 0 & 276.0--438.2 & 12--13 & 79.7--113.5 \\
Far rear & Nominal & 300 & 0--7 & 160.0--488.3 & 0--89 & 34.9--325.0 \\
Far rear & High & 300 & 0 & 975.9--1201.6 & 0--105 & 38.9--356.4 \\
\bottomrule
\end{tabular*}
\end{table}

On the $256\times256$ detector grid, the median size of the projected bus bounding box shrinks from $89.7\times77.8$~px in near ring-side views to $51.7\times44.6$~px in far ring-side views---spanning roughly $13\times11$ cells on the $64\times64$ heatmap. To separate this apparent-scale bottleneck from high-frequency sensor detail lost during downsampling, we froze the three +DR detectors and compared single-precision full-frame inference (35.76\% mean laboratory pass rate, corresponding to 33.41\% under mixed precision in Table~\ref{tab:7}) against a second pass on a twofold-enlarged $128\times128$ region centered on the first-pass predictions of the bus corners, evaluated both by bilinearly upsampling the region from the $256\times256$ input and by downsampling the corresponding $1024\times1024$ native sensor window (Table~\ref{tab:9}; Supplementary Section~S5).

\Needspace{14\baselineskip}
On the 3,900 far laboratory pairs, enlarging the low-resolution crop by a factor of two without adding any sensor detail raised the mean pass rate from 22.65\% to 70.97\% (+48.32~pp; 95\% run-level CI: 31.73 to 62.38~pp), whereas resampling from the full-resolution sensor image yielded 72.05\%, adding only 1.09~pp (95\% CI: $-3.56$ to $+4.86$~pp). Conversely, on near-range pairs---where the target is already large---applying the same fixed twofold window occasionally clipped peripheral corners and magnified the bus beyond the apparent scales seen during full-frame training, reducing the mean pass rate from 66.75\% to 56.83\% (52.06\% on sensor crops). Across the separately sampled far viewpoints, twofold enlargement narrowed the synthetic-to-laboratory pass-rate gap from 76.76 to 24.29~pp at 50~mm and 5\textdegree{}, though under stricter 20~mm and 2\textdegree{} thresholds the far laboratory rate rose more modestly from 1.91\% to 4.63\% while the synthetic pass rate dropped from 82.80\% to 24.56\% (Supplementary Section~S5). Because fixed-window enlargement alters surrounding image context alongside apparent target size, these results directly point to the need to develop scale-adaptive region-of-interest detectors.

\begin{table}[!htbp]
\centering
\caption{Three-seed mean pass rates (\%) for frozen stereo +DR detectors evaluated in single precision at 50~mm and 5\textdegree{}. The far gap compares 281 synthetic and 3,900 laboratory pairs (synthetic minus laboratory); near and all laboratory columns cover 1,650 and 5,550 pairs.}\label{tab:9}
\fontsize{9.6}{11.4}\selectfont
\setlength{\tabcolsep}{2.3pt}
\begin{tabular*}{\linewidth}{@{\extracolsep{\fill}}lrrrrr@{}}
\toprule
\textbf{Input} & \textbf{Far synth.} & \textbf{Far lab.} & \textbf{Gap (pp)} & \textbf{Near lab.} & \textbf{All lab.} \\
\midrule
Full frame & 99.41 & 22.65 & 76.76 & 66.75 & 35.76 \\
Enlarged region & 95.26 & 70.97 & 24.29 & 56.83 & 66.76 \\
Sensor crop & — & 72.05 & — & 52.06 & 66.11 \\
\bottomrule
\end{tabular*}
\end{table}

\FloatBarrier
\Needspace{5\baselineskip}
\subsection{Persistence of errors along laboratory trajectories}\label{sec:6.4}

\begin{figure}[!htbp]
\centering
\includegraphics[width=0.98\linewidth]{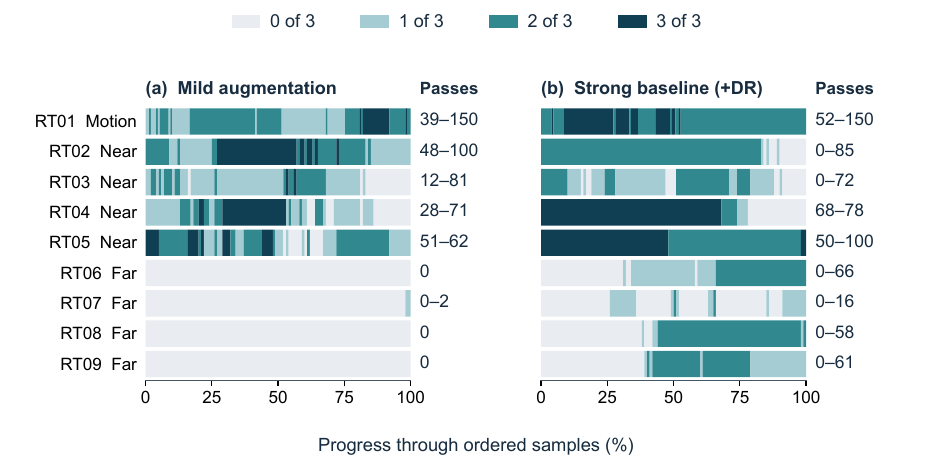}
\caption{Frame-by-frame pass outcomes in laboratory sample order for mild augmentation and +DR. RT01 contains 150 pairs. Each near (RT02--RT05) and far (RT06--RT09) approach contains 100. Color counts successful seeds per step. Numbers on the right give the range of pass counts per seed.}\label{fig:11}
\end{figure}

The mild baseline failed at every step of the far approaches RT06, RT08 and RT09 for every seed (Fig.~\ref{fig:11}). Across the four far approaches, it passed on 0, 2 and 0 of 400 pairs in seed order. With full-frame +DR, the corresponding counts were 0, 197 and 143. Although the three +DR detectors showed almost identical accuracy on synthetic validation, failures for the seed with weaker generalization persisted throughout entire laboratory trajectories. Because RT01--RT09 were recorded in stop-and-capture mode (median trigger interval 3.971~s), these sequences benchmark ordered multi-step estimation and discrete trajectory filtering rather than continuous high-rate motion blur.

\FloatBarrier

\Needspace{5\baselineskip}
\subsection{Range extrapolation in full-scale paired-background sequences}\label{sec:6.5}

\begin{figure}[!htbp]
\centering
\captionsetup{width=0.94\linewidth}
\includegraphics[width=0.94\linewidth]{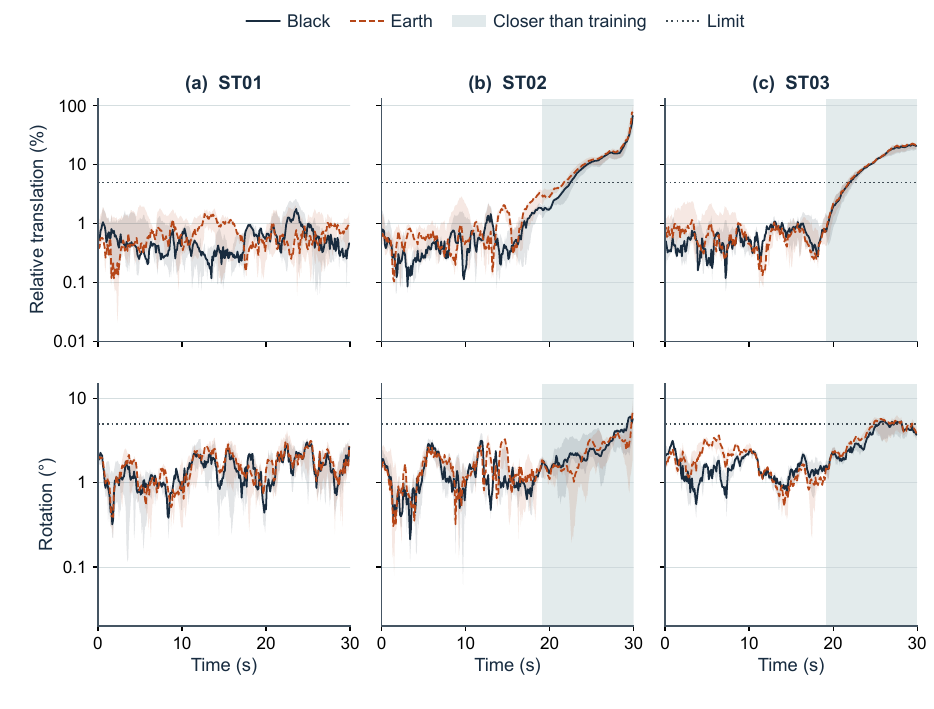}
\caption{Full-scale stereo errors over simulation time. Solid and dashed lines and shaded bands give the median and range across three seeds at each matched motion state. Shading marks approaches closer than training on ST02 and ST03. Horizontal dotted lines indicate 5\% and 5\textdegree{}.}\label{fig:12}
\end{figure}

Across the full-scale paired-background sequences, the pass rate across all 682 motion states within the monocular training range (6.403--20.141~m) was 100\% against both deep-space black and Earth backgrounds for every seed (Table~\ref{tab:10}). Trajectory ST01 remained entirely within this range across all 300 steps, whereas ST02 and ST03 each approached from roughly 12~m to 4~m, placing 109 states per trajectory closer than any training example (Fig.~\ref{fig:12}). Every failure occurred within this close-approach extrapolation zone (4.00--5.54~m), where only 55--70 of 218 states passed against black and 51--62 against Earth; by comparison, the same detector passed 95.71--96.29\% of the 4,500 static monocular test frames (Supplementary Section~S6). Across all 900 pose-matched states, substituting Earth for black sky lowered the overall stereo pass rate by just 0.44--1.22~pp (81.89--83.56\% versus 81.44--82.67\%), altering the outcome on only 4--11 borderline states per seed while 148--163 states at very close range failed in both scenes. Scale extrapolation during terminal approach thus dominated over Earth-background clutter.

\begin{table}[!htbp]
\centering
\caption{Full-scale stereo outcomes for matched states. Gap equals the black minus Earth pass rate in percentage points. The final two rows split the same 900 states by the monocular training range. Intervals span the three seeds within each column.}\label{tab:10}
\fontsize{9.6}{11.4}\selectfont
\setlength{\tabcolsep}{2.3pt}
\begin{tabular*}{\linewidth}{@{\extracolsep{\fill}}lrrrrrr@{}}
\toprule
\textbf{Motion} & \textbf{States} & \textbf{Both} & \textbf{Black only} & \textbf{Earth only} & \textbf{Neither} & \textbf{Gap (pp)} \\
\midrule
ST01 & 300 & 300 & 0 & 0 & 0 & 0.00 \\
ST02 & 300 & 217--225 & 3--8 & 0 & 69--79 & 1.00--2.67 \\
ST03 & 300 & 215--224 & 1--3 & 0 & 73--84 & 0.33--1.00 \\
\addlinespace[3pt]
All & 900 & 733--744 & 4--11 & 0 & 148--163 & 0.44--1.22 \\
\addlinespace[3pt]
In range & 682 & 682 & 0 & 0 & 0 & 0.00 \\
Closer & 218 & 51--62 & 4--11 & 0 & 148--163 & 1.83--5.05 \\
\bottomrule
\end{tabular*}
\end{table}

\FloatBarrier
\Needspace{10\baselineskip}
\subsection{Pose-guided stereo triangulation on the docking ring}\label{sec:6.6}

To quantify the geometric accuracy ceiling of the calibrated stereo rig when fine structural features are resolved, we evaluated fitting accuracy when the reference pose guided extraction of the 15 docking-ring mounting-hole centers~\cite{collins2014}. Qualifying pairs required both eyes to match at least six holes distributed around the ring circumference; 868 of the 5,550 laboratory pairs (15.64\%) across 13 runs met this criterion, including only 3 of 1,500 high-illuminance pairs where specular saturation washed out hole contrast (Table~\ref{tab:4}). All methods were scored against out-of-fold reference poses fitted without the corresponding run (Table~\ref{tab:11}).

\begin{table}[!htbp]
\centering
\caption{Pose fitting on the same 868 qualifying pairs. Guided fits use hole-center correspondences extracted with the aid of the reference pose. The image-only row reports ranges of median errors and pass counts across three seeds for full-frame stereo +DR. Supplementary Table~S5 gives per-seed results.}\label{tab:11}
\fontsize{9.6}{11.4}\selectfont
\begin{tabular*}{\linewidth}{@{\extracolsep{\fill}}lrrr@{}}
\toprule
\textbf{Input and fit} & \textbf{Translation (mm)} & \textbf{Rotation (\textdegree{})} & \textbf{Passes} \\
\midrule
Guided, left & 4.11 & 0.45 & 866 \\
Guided, right & 5.08 & 0.56 & 852 \\
Guided, stereo & 3.25 & 0.52 & 867 \\
\midrule
Image only, stereo +DR & 31.81--89.18 & 3.03--5.27 & 126--576 \\
\bottomrule
\end{tabular*}
\end{table}

With reliable hole correspondences, joint stereo triangulation lowered median translation error from 4.11 to 3.25~mm relative to monocular fitting (with median rotation error shifting slightly from 0.45\textdegree{} to 0.52\textdegree{}) and passed 867 of 868 pairs, whereas the unguided full-frame stereo +DR detector passed 126--576 pairs across seeds. This result confirms millimeter-level triangulation accuracy on the physical stereo rig and identifies front-end perception under harsh illumination, rear viewing angles and small apparent target scale as the main bottleneck for cross-domain transfer across the full 5,550-pair benchmark.

\Needspace{8\baselineskip}

\section{Conclusions}\label{sec:7}

We have introduced and open-sourced ASTRA-6D v1, a dual-scale spacecraft pose estimation dataset combining 77,476 core synthetic and real laboratory images (100,476 with extension) together with calibrated camera models, reference 6D poses, independent stereo-matched depth maps and 3D spacecraft CAD models. Unlike existing monocular or purely simulated benchmarks, ASTRA-6D pairs 5,550 real stereo pairs of a non-cooperative $1{:}5$ spacecraft mock-up with 6,000 shared-calibration synthetic stereo pairs across 4.04--11.36~m full-scale equivalent ranges and fortyfold fixed-exposure illuminance changes, complemented by pose-matched full-scale stereo approach sequences against deep-space black and Earth backgrounds. Our benchmark evaluations show that physics-motivated domain randomization unlocks a consistent +2.76~pp stereo advantage over monocular PnP on real imagery, that twofold target-region enlargement lifts distant laboratory pass rates from 22.65\% to 70.97\% without extra sensor resolution, and that full-scale estimators remain insensitive to Earth-background clutter within the training range with degradation concentrated in scale extrapolation at very close range. By openly releasing both physical stereo captures and 3D target models, ASTRA-6D provides a unified foundation for future research on scale-adaptive region-of-interest detection, physically based domain adaptation and sequential stereo pose tracking.

\Needspace{10\baselineskip}
\section*{Data and code availability}

The ASTRA-6D v1 dataset archive---comprising the image partitions, split records, landmark annotations, camera calibration files and part-labeled reference meshes---is publicly hosted on Hugging Face at {\urlstyle{same}\url{https://huggingface.co/datasets/HIT-last-rookie/ASTRA-6D-v1}}. The companion project repository at {\urlstyle{same}\url{https://github.com/hit-last-rookie/ASTRA-6D-v1}} provides the source Blender models and PLY spacecraft meshes, laboratory testbed documentation and ten full-resolution sample stereo pairs from trajectory RT02, alongside all 100 full-resolution pairs of RT02 in the \href{https://github.com/hit-last-rookie/ASTRA-6D-v1/releases/tag/sample-data}{sample-data} release.

\FloatBarrier
\section*{CRediT authorship contribution statement}
\textbf{Yifan Yang:} Conceptualization, Methodology, Software, Validation, Formal analysis, Investigation, Data curation, Writing -- original draft, Writing -- review \& editing, Visualization.
\textbf{Zongwu Xie:} Conceptualization, Resources, Supervision, Project administration, Funding acquisition, Writing -- review \& editing.
\textbf{Tianqi Tang:} Methodology, Software, Validation, Investigation, Data curation, Writing -- review \& editing.
\textbf{Yang Liu:} Conceptualization, Methodology, Resources, Supervision, Project administration, Funding acquisition, Writing -- review \& editing.
\textbf{Yonglong Zhang:} Software, Validation, Investigation, Data curation, Visualization, Writing -- review \& editing.
\textbf{Shuyuan Li:} Software, Validation, Investigation, Data curation, Writing -- review \& editing.
\textbf{Guanning Yao:} Investigation, Resources, Validation, Writing -- review \& editing.

\section*{Declaration of competing interest}
The authors declare that they have no known competing financial interests or personal relationships that could have appeared to influence the work reported in this paper.

\section*{Funding}
This research was supported in part by the National Natural Science Foundation of China (Grant No. 52475012) and the Natural Science Foundation of Heilongjiang Province for Excellent Young Scholars (Grant No. YQ2024E018). The funding sponsors had no role in study design, data collection and analysis, decision to publish, or preparation of the manuscript.

\section*{Declaration of generative AI and AI-assisted technologies in the writing process}
During the preparation of this work, the authors used generative AI tools solely to improve the readability and language of the manuscript. After using these tools, the authors reviewed and edited the content as needed and take full responsibility for the content of the published article.

\FloatBarrier
\bibliographystyle{elsarticle-num}
\bibliography{references}
\end{document}